\documentclass[11pt,a4paper]{article}
\usepackage[margin=25mm]{geometry}
\usepackage[T1]{fontenc}
\usepackage{lmodern,microtype,amsmath,amssymb,booktabs,graphicx,placeins}
\usepackage[hidelinks]{hyperref}
\title{Beyond Marginal Calibration in Gaussian Inverse Problems for Slice-Wise Reconstruction}
\author{Rohan Sharma, Arjun Mehta, Dev Kapoor, Rahul Patel, Karan Shah,\\ Darshan Joshi\\ \small $^{1}$Indian Institute of Technology Delhi,
New Delhi, India}
\date{}
\begin{document}
\maketitle
\begin{abstract}
Slice-wise generative reconstruction can produce plausible individual images while misrepresenting uncertainty in measurements computed across slices. This study isolates the effect of cross-slice covariance using a linear Gaussian inverse problem with an analytically available posterior. Five covariance constructions share the exact posterior mean and marginal variances: independent residuals, fixed autoregressive correlation, prior autoregressive correlation, a shared residual, and the exact conditional covariance. Six acquisition and prior configurations are evaluated with 6,000 synthetic realizations each. Under prior correlation 0.9 and sampling every fourth slice, nominal 90\% intervals for the axial mean cover 56.20\% of targets with independent residuals and 96.33\% with fixed correlation 0.8; coverage for adjacent differences is 99.46\% and 80.63\%, respectively. The exact covariance gives 89.80\% and 90.02\%. Empirical coverage agrees with the analytic Gaussian prediction within 1.52 percentage points across the complete design. These results distinguish marginal calibration, inter-slice smoothness and uncertainty in derived measurements. The benchmark is a controlled statistical model, not an evaluation of a trained diffusion network or patient images.
\end{abstract}

\section{Introduction}
Volumetric reconstruction is increasingly addressed through generative image priors. A practical architecture learns a distribution of two-dimensional images and applies it repeatedly along the acquisition axis. Such a construction can reduce the training burden relative to fully volumetric priors, but creates a distinction between the distribution of a single reconstructed plane and the distribution of a complete volume. A visually acceptable slice does not establish that the joint distribution of reconstructed slices is appropriate. This distinction matters even when the final output is not an image intended for direct inspection. Quantities such as a mean signal in a region, a change across adjacent sections, or a difference between widely separated locations depend on multiple parts of a volume. Their uncertainty may be sensitive to dependence between reconstruction errors.

Diffusion methods offer a particularly clear example of this challenge because a reconstruction algorithm can include repeated random perturbations as well as deterministic data-consistency operations. The inter-slice consistent stochasticity (ISCS) method of Du and colleagues modifies the random components in a slice-wise solver to encourage continuity \cite{du}. Their reported evaluations consider sparse-view CT, limited-angle CT and MRI super-resolution. The authors contrast independent noise, identical noise and noise generated by interpolation between random anchors. These experiments motivate a separate question: how does coupling uncertainty across slices affect the reliability of quantities derived from the reconstructed volume? Coupling may help eliminate discontinuities in individual realizations, but the degree of correlation desirable for visual coherence need not be the correlation required for correct predictive uncertainty.

The question is also relevant to medical evidence generation. MedDream learns a shared radiograph--text representation for reasoning and conditional evidence generation \cite{world}. In that setting, generated evidence is intended to be interpretable in relation to observations. The present work addresses a different problem, namely uncertainty propagation through a linear measurement functional. It is useful to distinguish an image sample that looks consistent with a prior from evidence whose uncertainty is quantitatively supported by the measurement model. No radiograph or report is used here. Rather than evaluate clinical validity, we analyze a mathematical failure mode that can be investigated without access to patient data.

One obstacle to studying this failure mode in a large generative network is that its posterior distribution is rarely available in closed form. Differences in reconstruction quality can be attributed to many interacting components: learned scores, numerical solvers, measurement constraints, training data and random-number policies. A direct comparison of several complete systems would not isolate the covariance of their residuals. Conversely, a model with a known joint conditional distribution permits a controlled comparison in which the mean and each coordinate variance are held fixed. If the interval for a derived quantity changes under this control, the difference cannot be attributed to improved point estimation or wider marginal intervals.

This article therefore constructs an axial Gaussian sequence as a surrogate for a single spatial coefficient followed across sections. We simulate sparse noisy observations and calculate the exact conditional distribution. Candidate approximations replace only its correlation matrix. The design contrasts independent uncertainty, stationary exponential correlation with a prescribed coefficient, correlation copied from the prior and a perfectly shared random variable. The exact conditional covariance provides a reference. The use of a known mean is deliberate: the experiment does not assess how accurately a practical algorithm recovers that mean. It assesses the consequences of reporting the wrong joint uncertainty even when the mean and coordinate-level variance are correct.

The analysis has three components. First, it derives the variance and coverage of a general linear functional under a misspecified covariance. Second, it evaluates the magnitude of this effect for a single slice, the average of all slices, local differences and an endpoint contrast across a grid of acquisition settings. Third, it compares the empirical results against exact Gaussian coverage calculations, providing a check on the numerical pipeline. The contribution is an interpretable benchmark for dependence-sensitive uncertainty evaluation, rather than a new reconstruction architecture. The findings are intended to guide the design of future assessments of learned volumetric reconstruction, not to recommend a clinical sampling policy.

\section{Related work}
\subsection{Generative priors and inverse problems}
Denoising diffusion probabilistic models introduce a sequence of noise perturbations and learn the reverse generative process \cite{ho}. Score-based stochastic differential equations extend this view to continuous time and connect sampling with numerical solution of stochastic dynamics \cite{song}. In inverse problems, measurement information must be incorporated in addition to the learned unconditional prior. Diffusion posterior sampling provides an approach to this combination for noisy inverse problems \cite{dps}. Earlier generative-prior work in MRI examines posterior sampling under measurement constraints using learned image distributions \cite{jalal}. DDIM permits alternative sampling trajectories, including deterministic sampling conditional on the initial state \cite{ddim}. Decomposed diffusion sampling combines diffusion-based reconstruction with Krylov subspace operations \cite{dds}. These examples emphasize that the numerical trajectory and the measurement update can each affect the output distribution. These methods motivate evaluating ensembles of reconstructions, but the existence of an ensemble does not by itself certify that its joint law equals the actual posterior.

In a Bayesian formulation, uncertainty depends jointly on the prior and observation operator. If observations are informative for only some directions in the state space, ambiguity can remain in other directions. A learned prior supplies a distribution over these directions, and its quality affects the reconstruction. A change to a sampling procedure may change the spread of reconstructed quantities without changing the apparent fidelity of a typical reconstruction. In our simplified Gaussian setting, the conditional law is available analytically, allowing us to separate covariance misspecification from other sources of inference error. The experiment is not an implementation of the cited diffusion methods; their role is to motivate the conditional uncertainty problem.

\subsection{Inter-slice consistency and spatial evidence}
A two-dimensional prior does not explicitly encode a volumetric joint law. The ISCS study \cite{du} addresses this through correlated stochastic inputs to an existing reconstruction solver. Its geometric construction uses spherical interpolation of random vectors. The current study does not reproduce that construction: the stationary autoregressive and rank-one matrices used here are deliberately simpler covariance controls. In a nonlinear iterative sampler, correlation of injected noise is not necessarily equal to correlation of the final errors. A distinction between those two objects is essential when using a surrogate experiment to reason about learned algorithms.

Spatial consistency also has a semantic dimension. Xi and colleagues describe grounding radiology report findings into medical image segmentation \cite{ground}. Their work addresses localization of report information in the image. Anatomical localization and probabilistic calibration are distinct objectives: preserving the location of a finding is not sufficient to know the uncertainty of a numerical summary over a volume. The present benchmark uses elementary linear projections in place of clinical segmentation outcomes. Such projections are not claims about lesion volume or morphology, but they provide transparent examples of how joint uncertainty enters downstream computation.

\subsection{Gaussian conditional distributions and spatial covariance}
Gaussian process regression provides standard tools for specifying a prior covariance and updating it after observing noisy data \cite{gp}. A stationary covariance can have a nonstationary posterior when measurements occur at particular locations. Thus a prior correlation coefficient alone does not fully characterize uncertainty after observation. This is important in sparse acquisition: observed and unobserved coordinates may have substantially different marginal variances, and the conditional association between neighboring coordinates may depend on their relative position to the observed sections.

A stationary exponential covariance is a useful baseline because it is positive semidefinite for the coefficients considered here and is easy to interpret. It represents a decay of correlation with axial distance. A shared random variable represents the opposite extreme, where all coordinates are perfectly correlated after marginal rescaling. The independent baseline omits all off-diagonal terms. Each extreme is a valid Gaussian construction, but neither can generally represent the conditional dependence induced by the particular observation operator. Comparing these constructions after matching marginal variances avoids conflating incorrect dependence with coordinate-level scale errors.

\subsection{Calibration of derived quantities}
Probabilistic forecasting distinguishes the calibration of a distribution from its sharpness \cite{gneiting}. A broad interval can cover most outcomes while offering little precision, whereas a narrow interval may be useful only if its actual coverage is adequate. In high-dimensional problems, a test of coordinate-wise calibration is not necessarily a test of joint calibration. Evaluating projections or task-specific summaries extends the diagnostic beyond individual coordinates. A linear functional provides the simplest example because its variance is a quadratic form of the covariance matrix.

Simulation-based calibration offers a complementary strategy for checking Bayesian computation against a known generative model \cite{sbc}. The present diagnostic is narrower: it uses analytic central intervals for selected projections, rather than a general posterior rank test. The exact reference distinguishes implementation error from intentional covariance misspecification.

For this reason we examine both the mean and differences across slices. Their weight vectors have different signs. Positive covariance increases the variance of an average, while the same covariance can decrease the variance of a difference. Consequently a method can simultaneously be overly confident for one task and overly conservative for another. A single scalar measure of interval quality, averaged over heterogeneous outcomes, may obscure this behavior. Our experiments retain the identity of each functional, and compare the predicted variance and measured coverage separately. This design complements visual reconstruction metrics but does not replace them.

\section{Methods}
\subsection{A tractable axial inverse problem}
Let $x\in\mathbb R^{S}$ be a sequence of coefficients, with $S=32$. The prior is zero-mean Gaussian with correlation matrix
\begin{equation} K_{ij}=\rho^{|i-j|},\qquad \rho\in\{0,0.6,0.9\}. \end{equation}
The diagonal is one, including when $\rho=0$. The measurement operator $H$ selects every $h$th coordinate starting at zero, with $h\in\{2,4\}$. Measurements satisfy
\begin{equation} y=Hx+\eta,\qquad \eta\sim\mathcal N(0,\sigma^2I),\quad \sigma=0.5. \end{equation}
The measurement noise is independent of the prior draw within each realization. This is an abstract sequence model and does not approximate a specified CT projection geometry or MRI k-space trajectory. A physical distance unit is not assigned to the slice index. The experiment therefore represents sparse observations of a correlated coefficient rather than a simulated scanner.

The exact conditional mean $m$ and covariance $C$ are
\begin{align} G&=KH^\top(HKH^\top+\sigma^2I)^{-1},\\ m&=Gy,\\ C&=K-GHK. \end{align}
The covariance is independent of the measured values in this linear Gaussian model. The code verifies the alternative precision identity $C=(K^{-1}+\sigma^{-2}H^\top H)^{-1}$ in each design cell. This provides a numerical check on the conditioning expression. All comparisons use the same $m$ and $C$ diagonal. Thus posterior mean squared error is identical across the five methods, and is not a ranking criterion in this experiment.

\subsection{Covariance constructions}
Set $d_i=\sqrt{C_{ii}}$ and $D=\operatorname{diag}(d_i)$. A candidate predictive law is $\mathcal N(m,Q)$, where $Q=DRD$ for a correlation matrix $R$. The four approximations and the exact reference are specified in Table~\ref{tab:methods}. All are positive semidefinite; the shared construction is singular but remains a valid Gaussian law. The fixed coefficient 0.8 is a chosen stress-test value, not tuned on simulated outcomes. Prior AR has access to the true prior coefficient but not the conditional correlation. This distinguishes knowledge of the generative prior from correct conditioning on observations.
\begin{table}[htbp]\centering\caption{Covariance controls with identical conditional marginal variances.}\label{tab:methods}\begin{tabular}{ll}\toprule Method & Candidate correlation \\\midrule Independent & $R=I$ \\ Fixed AR(0.8) & $R_{ij}=0.8^{|i-j|}$ \\ Prior AR & $R=K$ \\ Shared & $R=\mathbf{1}\mathbf{1}^\top$ \\ Exact & $R=D^{-1}CD^{-1}$ \\\bottomrule\end{tabular}\end{table}

\subsection{Functional uncertainty}
For a fixed vector $a$, the scalar target $u=a^\top x$ has conditional mean $a^\top m$ and variance $v=a^\top Ca$. The candidate variance is $q=a^\top Qa$. A central nominal 90\% interval takes the form
\begin{equation} I_Q(a,y)=[a^\top m-z\sqrt q,\;a^\top m+z\sqrt q],\quad z=\Phi^{-1}(0.95).\end{equation}
Since the actual residual $a^\top(x-m)$ is normal with variance $v$, the conditional and unconditional coverages coincide:
\begin{equation} c_Q(a)=2\Phi\left(z\sqrt{q/v}\right)-1.\label{eq:coverage}\end{equation}
The formula holds for $q=0$ by continuity since $v>0$ for every nonzero functional here. It is not an approximation based on an empirical normal fit. It is derived directly from the assumed simulator. A useful diagnostic is $q/v$, the ratio of reported to true variance. Equal marginal variances guarantee a ratio of one for a coordinate functional, but not for a general projection.

The four functional groups are: coordinate index 15 (zero-based), the average of all 32 coordinates, all 31 first differences, and the final coordinate minus the first. For the local differences we average over the 31 positions within each realization and then over realizations. We also average the analytic coverages of the individual differences, rather than applying Eq.~\ref{eq:coverage} to an average variance ratio. The latter operation is generally not valid because the coverage function is nonlinear. The adjacent-difference observations are correlated and are not treated as independent samples for inference.

\subsection{Simulation and evaluation protocol}
Each of the six configurations is evaluated with six seeded batches of 1,000 independent sequences, using seeds 810--815. The same simulated truths and measurements are reused for every covariance approximation. The random streams also reuse the seed values across configurations, so aggregate results across design cells are descriptive and not independent replications. There are 36,000 realization-by-configuration observations. Each has a simulated latent sequence and a corresponding measurement. No model fitting, training set, or patient data is used. The recorded metrics include empirical coverage, analytic coverage, mean interval width, variance ratio and root mean squared point error. The complete grid is saved in CSV format, including seed-level values. We additionally compute relative Frobenius covariance error and average lag-one correlation. The numerical checks require covariance symmetry and positive semidefiniteness up to floating point tolerance, identical diagonal values, and agreement of empirical and analytic coverage within 0.035. These checks verify the implementation, not clinical performance.

\section{Results}
\subsection{Identical marginals, distinct correlation structure}
\begin{figure}[htbp]\centering\includegraphics[width=\linewidth]{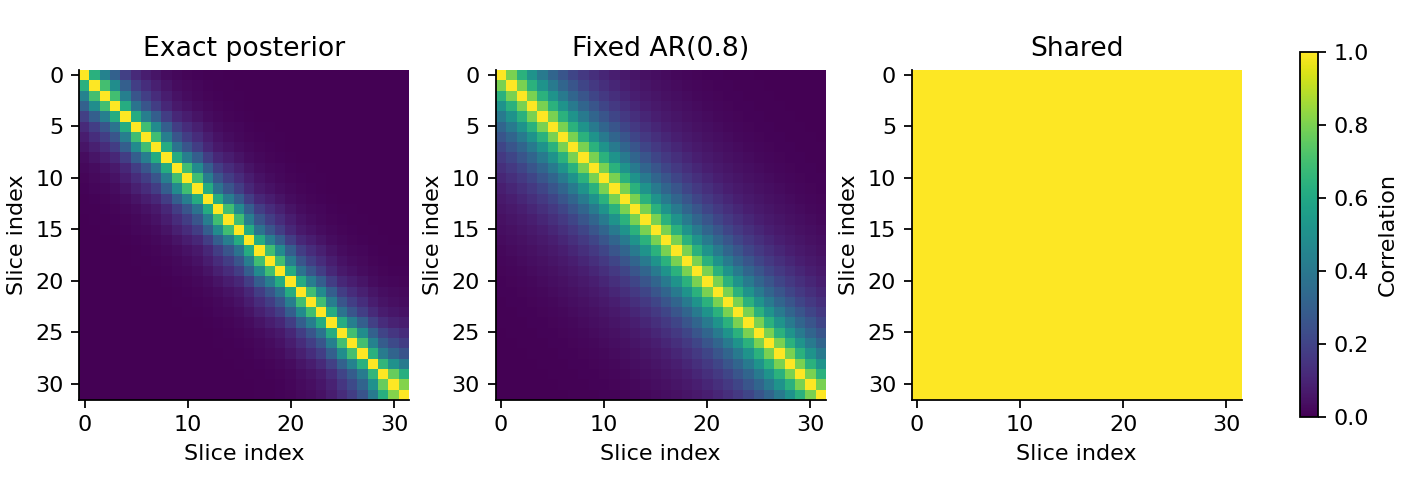}\caption{Conditional correlation and two approximation matrices for $\rho=0.9$, $h=4$. All are rescaled to identical posterior marginal variances in the experiment.}\label{fig:corr}\end{figure}

Figure~\ref{fig:corr} compares correlation matrices for the high-dependence configuration with observations every fourth coordinate. The exact conditional correlation is not a function of lag alone. Observation locations interrupt correlations that would otherwise persist in the stationary prior. The fixed AR matrix is stationary by construction; the shared matrix has no decay. All yield the exact same coordinate-level intervals, but uncertainty for combinations of coordinates changes. In particular, the shared construction has rank one, so realizations from it lie along a single direction of residual variation. Its marginal agreement does not make it a useful joint representation in this setting.
\subsection{Coverage across functionals and configurations}
\begin{table}[htbp]\centering\small\caption{Empirical 90\% interval coverage (\%) at stride four. Each row uses 6,000 realizations.}\label{tab:coverage}
\begin{tabular}{lrrrr}\toprule
Prior $\rho$: method & Slice 15 & Mean & Adj. diff. & Endpoint \\ \midrule
0: Independent & 89.20 & 90.37 & 90.11 & 89.72 \\
0: Fixed AR(0.8) & 89.20 & 99.98 & 61.73 & 89.70 \\
0: Prior AR & 89.20 & 90.37 & 90.11 & 89.72 \\
0: Shared & 89.20 & 100.00 & 28.59 & 59.83 \\
0: Exact & 89.20 & 90.37 & 90.11 & 89.72 \\
0.9: Independent & 90.08 & 56.20 & 99.46 & 90.43 \\
0.9: Fixed AR(0.8) & 90.08 & 96.33 & 80.63 & 90.42 \\
0.9: Prior AR & 90.08 & 99.45 & 65.93 & 89.88 \\
0.9: Shared & 90.08 & 100.00 & 22.75 & 48.15 \\
0.9: Exact & 90.08 & 89.80 & 90.02 & 90.43 \\
\bottomrule
\end{tabular}\end{table}
\begin{table}[htbp]\centering\small\caption{Candidate-to-exact variance ratios for the high-dependence condition, stride four.}\label{tab:ratio}
\begin{tabular}{lrrrr}\toprule
Method & Slice 15 & Mean & Adj. diff. & Endpoint \\ \midrule
Independent & 1.000 & 0.225 & 3.003 & 1.000 \\
Fixed AR(0.8) & 1.000 & 1.684 & 0.633 & 0.999 \\
Prior AR & 1.000 & 2.950 & 0.337 & 0.967 \\
Shared & 1.000 & 7.047 & 0.041 & 0.143 \\
Exact & 1.000 & 1.000 & 1.000 & 1.000 \\
\bottomrule
\end{tabular}\end{table}
\begin{table}[htbp]\centering\small\caption{Empirical coverage (\%) at moderate prior correlation 0.6, comparing acquisition strides.}\label{tab:stride}
\begin{tabular}{lrrrr}\toprule
Stride: method & Slice 15 & Mean & Adj. diff. & Endpoint \\ \midrule
2: Independent & 89.50 & 79.42 & 94.20 & 90.48 \\
2: Fixed AR(0.8) & 89.50 & 99.97 & 70.22 & 90.47 \\
2: Prior AR & 89.50 & 98.35 & 80.94 & 90.48 \\
2: Shared & 89.50 & 100.00 & 50.07 & 51.00 \\
2: Exact & 89.50 & 89.90 & 90.02 & 90.48 \\
4: Independent & 89.92 & 71.47 & 96.49 & 90.25 \\
4: Fixed AR(0.8) & 89.92 & 99.68 & 72.29 & 90.23 \\
4: Prior AR & 89.92 & 95.65 & 84.71 & 90.25 \\
4: Shared & 89.92 & 100.00 & 32.96 & 59.00 \\
4: Exact & 89.92 & 90.18 & 90.04 & 90.25 \\
\bottomrule
\end{tabular}\end{table}

The high-dependence configuration illustrates the competing errors. Independence understates uncertainty in the axial mean but overstates uncertainty of adjacent differences. Fixed AR(0.8) changes both directions of error: it produces broader mean intervals and narrower difference intervals than independence. It overshoots the correct mean variance, however, and understates difference variance. Copying the true prior AR coefficient does not restore correct coverage, even though the coefficient is known without estimation error. The exact reference agrees with the nominal level, subject to finite Monte Carlo variation. Table~\ref{tab:ratio} gives the corresponding variance ratios, and Table~\ref{tab:stride} compares the two acquisition strides at moderate prior correlation. Table~\ref{tab:coverage} shows the complete set of functional coverage values for the two extreme prior settings at stride four.

\begin{figure}[htbp]\centering\includegraphics[width=\linewidth]{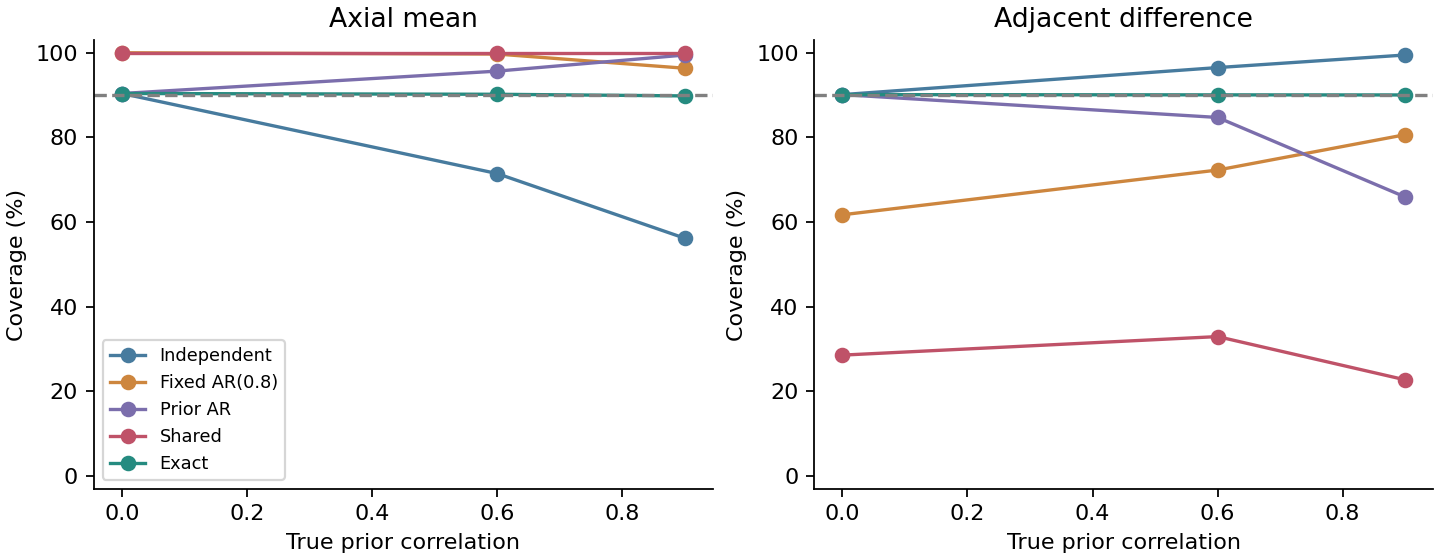}\caption{Empirical 90\% coverage for the axial mean and adjacent differences, by prior correlation at stride four. The dashed line indicates nominal coverage.}\label{fig:coverage}\end{figure}

Figure~\ref{fig:coverage} displays the change as the prior correlation varies. At zero prior correlation, independent and prior AR uncertainty are exact. Applying fixed or shared correlation nevertheless changes the distribution of derived quantities. Thus dependence injection is not intrinsically beneficial: if the conditional target is independent, it introduces a new error. At stronger correlation, the independent construction becomes inappropriate for aggregate uncertainty. The dependence structure must be assessed relative to the acquisition and the downstream functional.
\begin{figure}[htbp]\centering\includegraphics[width=\linewidth]{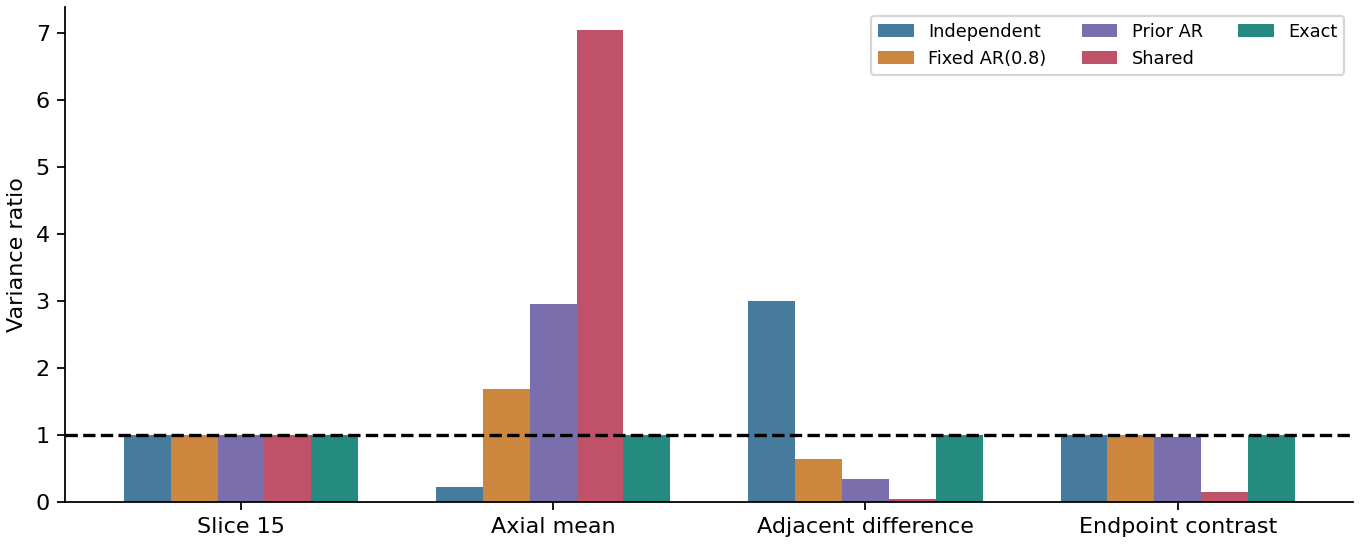}\caption{Ratio of candidate variance to exact conditional variance for four functional groups, $\rho=0.9$, $h=4$. The adjacent-difference ratio is averaged across positions.}\label{fig:ratio}\end{figure}

\subsection{Verification against the exact coverage formula}
\begin{figure}[htbp]\centering\includegraphics[width=.75\linewidth]{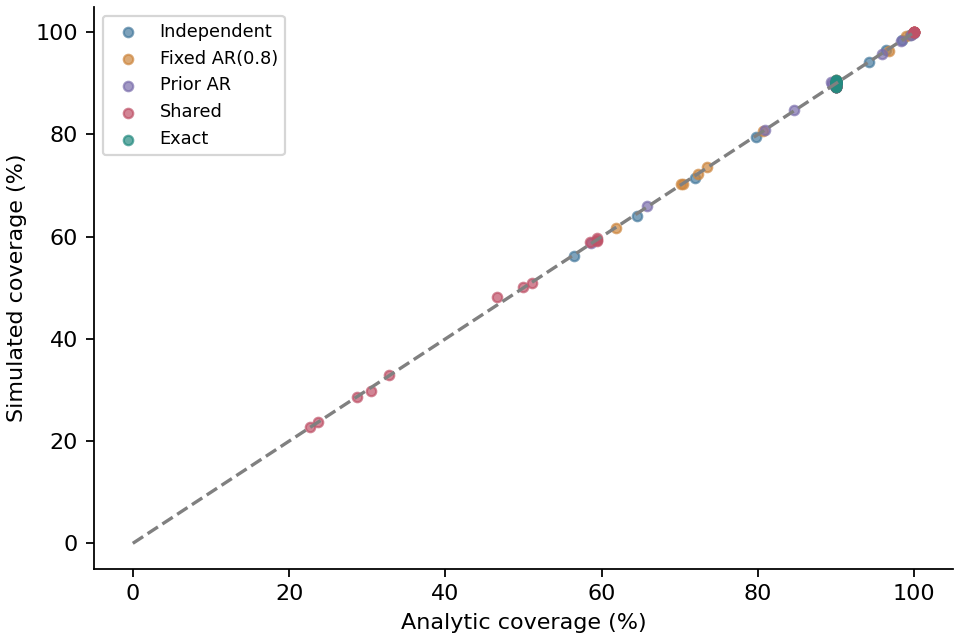}\caption{Analytic versus empirical coverage across all six configurations, five covariance constructions and four functional groups. Points may overlap.}\label{fig:agreement}\end{figure}

Figure~\ref{fig:agreement} compares analytic and empirical coverage for all method--design--functional combinations. The maximum absolute discrepancy is 0.015104, supporting the internal consistency of the simulation with Eq.~\ref{eq:coverage}. The shared construction can generate relatively narrow difference intervals but broad mean intervals. Even the narrower intervals are not informative if they fail to contain the target. Similarly, the near-complete coverage of a mean interval does not justify reporting it as a calibrated 90\% interval. The variance ratios in Fig.~\ref{fig:ratio} quantify this discrepancy without depending on the finite random sample.

\subsection{A characterization of undetectable marginal errors}
There is a general algebraic reason for the failure of coordinate-only evaluation. Let $B=Q-C$ be a symmetric matrix with zero diagonal. If the coordinate intervals match exactly, $B$ can still be nonzero. For each pair of distinct indices, write $e_i$ for the $i$th coordinate vector. Then
\begin{align}
 (e_i+e_j)^\top B(e_i+e_j)&=2B_{ij},\\
 (e_i-e_j)^\top B(e_i-e_j)&=-2B_{ij}.
\end{align}
Consequently, if both variances of every pairwise sum and difference are correct, then every entry of $B$ is zero. In fact the pairwise sums alone, together with the diagonals, are sufficient to identify the matrix. This does not mean every possible pair needs to be evaluated in a clinical study; it describes the information that a set of linear projection tests can contain. The four selected functional groups are not sufficient to characterize all entries of the covariance. A candidate can pass these particular tests and remain misspecified in other directions.

For a fixed functional, increasing $q/v$ increases the central interval coverage monotonically, but it also increases width. The target is not maximal coverage: the exact Gaussian interval simultaneously has the correct level and the width implied by the conditional distribution. In practice one could use a multivariate proper score or a task-specific interval score in addition to coverage. The latter should penalize both excessively wide intervals and misses. Such scores are not reported here because the aim is to isolate the variance mechanism rather than select a single aggregate ranking. This result also clarifies why a scalar global covariance error is not equivalent to uncertainty error for a particular task. Even a modest matrix discrepancy can be large relative to a small true variance of a difference functional.

\section{Discussion}
\subsection{Why aggregate and local uncertainty respond differently}
The variance of the axial average is $S^{-2}(\sum_i C_{ii}+2\sum_{i<j}C_{ij})$. Positive off-diagonal terms accumulate in this expression, potentially creating a large difference between independent and correlated predictive laws. The variance of a first difference instead subtracts twice the covariance of its two coordinates. Holding the diagonals fixed therefore creates opposite responses to increasing positive correlations. This mechanism, not a change in the conditional mean, explains the main findings. The experimental design deliberately excludes point-estimate improvements, so the results cannot be interpreted as showing that a particular reconstruction method yields a better mean image.

The posterior correlation is also affected by the measurement operator. In the Gaussian setting, conditioning reduces the covariance in a positive semidefinite sense relative to the prior, but normalized correlations need not change uniformly. An observed coordinate may have lower variance and a different dependence on its unobserved neighbors. Replacing the conditional correlation with a prior correlation can therefore be wrong even with exact knowledge of the prior. In a trained generative model the situation may be more complicated because the uncertainty depends on the measured image and on nonlinear sampling dynamics. A noise coupling coefficient cannot be interpreted as a calibrated posterior correlation coefficient without additional evidence.

\subsection{Designing dependence-sensitive reconstruction evaluation}
A possible evaluation protocol for a practical reconstruction system would retain multiple posterior-like samples for each measurement and compute predeclared downstream quantities on each sample. The empirical distribution of those quantities could be compared against reference volumes over a representative test set. Region averages, differences and task-specific measurements would complement voxel-level metrics. Coverage should be reported together with interval width, stratified by acquisition condition and relevant anatomical features. This procedure requires genuine measurements and reference values, and intervals must account for the uncertainty in the reference where appropriate. It is a proposal for subsequent research, not a completed validation in this article.

The distinction between image realism and measurement-supported evidence is relevant for generative medical imaging more broadly. A spatially coherent sample may be preferable for visualization, yet a set of coherent samples can remain overconfident about change across slices. Conversely, visual discontinuities may reflect overly independent uncertainty. We do not argue that the exact covariance of a Gaussian sequence should be imposed in a clinical diffusion sampler. Instead, the experiment shows that assessments of inter-slice consistency and joint uncertainty need distinct metrics. Neither one should be inferred exclusively from single-slice performance.

\section{Limitations}
The model contains one scalar coefficient per slice rather than a two- or three-dimensional image. Its prior and noise are Gaussian and known, and its measurement operator is a coordinate selector. It does not capture anatomical boundaries, nonlinear image features, scanner physics, or the behavior of a trained diffusion model. In particular, the study does not implement ISCS, DDIM, or any other learned sampler. It does not measure image quality, inference speed or clinical decision accuracy. Exact marginal matching is an idealized control; learned methods may be wrong both marginally and jointly. The fixed AR coefficient and acquisition strides are illustrative choices. The six seeds quantify Monte Carlo variation, not variation across clinical sites. These limitations constrain the results to the specified statistical benchmark.

\section{Conclusion}
Joint uncertainty is an independent dimension of volumetric reconstruction quality. In a Gaussian inverse problem, matching every marginal variance and the exact posterior mean does not guarantee calibrated uncertainty for quantities that combine slices. Independent, stationary correlated and shared covariance models can exhibit opposite coverage errors for regional averages and local differences. The exact coverage expression makes these effects transparent and is supported by the simulation. A dependence-sensitive evaluation can therefore complement assessments of point reconstruction and visual continuity. Extension to learned medical imaging systems requires measurements and reference images appropriate to the intended application.

\FloatBarrier
\section*{Declarations}
\textbf{Ethics and consent.} This is a computational simulation without human participants, patient records or animal experiments.

\textbf{Data and code availability.} The accompanying reproducibility archive contains executable Python code, seed-level metrics, aggregate results, figures, and numerical verification output. No external clinical data were used.

\end{document}